\documentclass[10pt,twocolumn,letterpaper]{article}

\usepackage[pagenumbers]{cvpr} %
\usepackage{tcolorbox}

\usepackage{cuted}

\definecolor{cvprblue}{rgb}{0.21,0.49,0.74}
\usepackage[pagebackref,breaklinks,colorlinks,allcolors=cvprblue]{hyperref}

\def\confName{CVPR}
\def\confYear{2027}

\title{Lifting with Nothing: Do We Need Complex Architectures for 2D-to-3D Lifting?}
\author{
Irhas Gill \qquad
Ravi Garg \qquad
Mahalakshmi Sabanayagam \qquad
Hemanth Saratchandran \qquad
Simon Lucey\\
Australian Institute of Machine Learning\\
Adelaide University\\
{\tt\small irhas.gill@adelaide.edu.au}
}
\begin{document}
\maketitle

\begin{strip}
    \centering
    \includegraphics[
        width=\textwidth,
        height=7.4cm,
        keepaspectratio
    ]{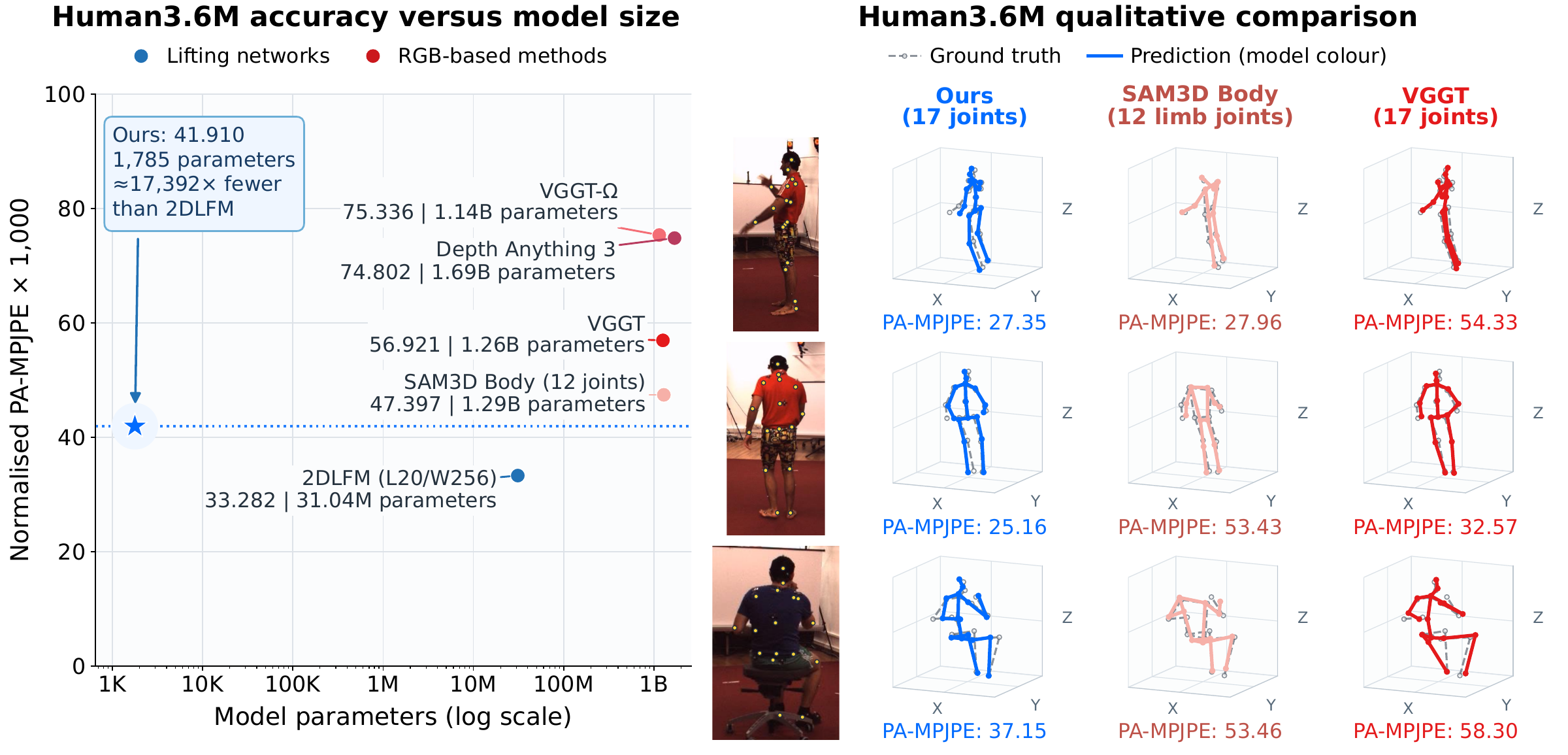}
    \captionsetup{hypcap=false}
    \captionof{figure}{
        \textbf{A simple linear network recovers 3D human pose with only 1,785 parameters and no 3D supervision.} The regularised linear model has 17,392x fewer parameters than 2DLFM, a state-of-the-art unsupervised 2D to 3D lifting foundation model. The lifting networks receive 2D landmarks while the RGB based foundation models receive images. Qualitative comparisons show performance on par with or exceeding the RGB-based foundation models.
    }
    \label{fig:hero}
    \captionsetup{hypcap=true}
\end{strip}

\begin{abstract}
Recovering 3D structure from 2D landmarks without 3D supervision is fundamentally ill-posed. Classical non-rigid reconstruction methods address this ambiguity through explicit structural priors, yet modern neural 2D-to-3D lifting approaches succeed largely without them. This raises a fundamental question: what inductive biases enable neural networks to learn meaningful 3D structure from 2D observations alone? We investigate this question through deep linear networks, showing that depth alone can provide a powerful inductive bias for unsupervised 3D lifting. We relate this behaviour to the spectral properties of both the input 2D landmarks and predicted 3D shapes, connecting the effectiveness of deep linear networks to their implicit low-rank bias. Leveraging these insights, we train a linear model with only 1,785 parameters on Human3.6M and no explicit 3D supervision that outperforms several RGB-based foundation models with billions of parameters, demonstrating exceptional parameter efficiency. We introduce endpoint activated networks, with a retained deep linear core to incorporate limited nonlinearity in improving lifting across more diverse object categories. On PASCAL3D+, these models significantly outperform established nonlinear lifting approaches such as PAUL and even get close to 2DLFM-level performance using a fraction of the parameters. Our findings establish deep linear networks as an effective foundation for parameter-efficient unsupervised 3D lifting, with limited nonlinearity extending their performance when greater expressivity is required.
\end{abstract}    
\label{sec:intro_clean}
\section{Introduction}
Recent advances in 3D reconstruction have been driven by increasingly large and complex neural architectures. With the advent of supervised deep learning, neural networks directly predicting 3D structure from a single image has become commonplace. RGB-based foundation models for recovering scene and object geometry such as VGGT, VGGT-$\Omega$, Depth Anything 3 and SAM3D Body \cite{wang2025vggt, wang2026vggtomega, lin2025depthanything3, yang2026sam3dbody} have strengthened the notion that 3D reconstruction from images has been almost solved. Despite their broad capabilities, \emph{RGB-based foundation models still struggle with lifting semantic keypoints} compared to lifting networks (Figure~\ref{fig:hero}). This motivates exploring 2D-to-3D lifting as an alternative approach to accurate articulated 3D reconstruction.

Lifting-based reconstruction is typically performed in two stages: 2D key-point detection followed by neural 2D-to-3D lifting. Supervised approaches for 2D-to-3D lifting~\cite{dabhi20243dlfm,martinez2017simpleeffectivebaseline3d} learn to map detected 2D key-points to their 3D locations in an object-centric reference frame. Building on their success, recent methods have explored learning this mapping without explicit 3D supervision~\cite{dabhi20262dlfm, wang2021paul, novotny2019c3dpo}. These methods typically minimise 2D reprojection error, as in classical structure-from-motion formulations. However, reprojection error alone is insufficient to resolve the ambiguities of 3D reconstruction, traditionally addressed in NR-SfM through additional priors. Restricting 3D shapes of objects to a low-dimensional space is one of the prevalent priors used in the literature to make optimization well-posed. We argue that analogous priors are incorporated into unsupervised lifting frameworks through architectural inductive biases. For example, while C3DPO~\cite{novotny2019c3dpo} explicitly constrains 3D shapes to a low-rank linear subspace and PAUL~\cite{wang2021paul} uses bottleneck MLPs which can be seen to enforce a low-dimensional nonlinear shape constraint. More recently, 2D-LFM~\cite{dabhi20262dlfm} introduced positional embeddings at every Transformer block to preserve landmark correspondence across layers to enable unsupervised lifting with transformers. While these ideas intuitively explain some seemingly plausible explanation for success of 2D-3D lifting, the nature of the inductive biases required for lifting remain poorly understood. 
This raises a fundamental question: 

\begin{tcolorbox}[
  colback=green!5!white,
  colframe=green!40!white,
  boxrule=0.45pt,
  arc=1.5pt,
  left=6pt,right=6pt,top=5pt,bottom=5pt,
  before skip=6pt,after skip=8pt
]
\textbf{Fundamental Question:} \emph{What inductive biases are sufficient for unsupervised 3D lifting, and how can they be introduced into lifting networks?}
\end{tcolorbox}

We investigate deep linear networks as a simple framework to understand the necessary inductive biases underlying 3D lifting. These networks are particularly appealing for two reasons. First, their absence of nonlinear activations makes them amenable to mathematical analysis. In particular, deep linear networks exhibit implicit spectral biases~\cite{arora2019implicit}, suggesting their strong connection with the popular low-rank shape priors traditionally used in NR-SfM. Second, as deep linear networks are mathematically collapsible to a single linear transformation (while keeping the inductive bias), they enable highly parameter-efficient and computationally inexpensive lifting. Owing to these properties of deep linear networks, we investigate the effects of depth, nonlinearity, and bottlenecks of MLPs in unsupervised 3D lifting. 

\begin{tcolorbox}[colback=green!5!white,colframe=green!40!white,boxrule=0.45pt,arc=1.5pt,left=6pt,right=6pt,top=5pt,bottom=5pt,before skip=6pt,after skip=8pt] \textbf{Key Findings:} Deep linear networks achieve strong reconstruction performance, sometimes outperforming substantially larger nonlinear models. Accurate lifting does not require explicit bottlenecks or nonlinear activations throughout the network. \end{tcolorbox}

Our experiments show that bottleneck and excessive non-linearities do not help and at times degrade performance. Limited nonlinearity improves reconstruction while retaining the spectral inductive bias of a deep linear core. On Human3.6M \cite{ionescu2014human36m}, a single-layer linear network with just 1,785 parameters, trained using only 2D landmarks, achieves lower 3D error than several supervised RGB-based models with billions of parameters. Deep linear networks are also inexpensive to deploy. Successive linear layers can be collapsed into a single layer after training, preserving the learned mapping without retaining the full deep network. Furthermore, we show that much of the improvement associated with depth can be recovered by explicitly applying spectral regularisation to shallow linear networks as well -- which improve training efficiency both in terms of Gflops and Memory.

This correspondence identifies spectral regularisation as an important contributor to their effectiveness. Crucially, it provides a more interpretable explanation for why these simple architectures can recover meaningful 3D structure from 2D supervision alone. 

We then introduce a minimally nonlinear network by adding activation functions at the beginning and end of a deep linear network. We show that successful 3D lifting does not depend on bottleneck dimensions. Instead, it arises from the implicit low-rank bias of depth acting on a higher-rank spectrum produced by nonlinear activations. These endpoint-activated networks remain highly parameter-efficient and easily analysable. Furthermore, they can be readily incorporated into state-of-the-art unsupervised lifting models to improve stability and performance.

Our contributions are:
\begin{itemize}
\item We investigate the inductive bias of unsupervised 2D-to-3D lifting and show empirically that explicitly regularised shallow linear networks can reproduce much of it.

\item We obtain compact lifting models by exploiting the simplicity of linear networks, demonstrating that strong lifting performance can be achieved without large nonlinear architectures.

\item We leverage our understanding to make 2dlfm stabler and significantly improve performance in data poor categories such as PASCAL3D+

\end{itemize}

\section{Related Work}

\paragraph{Structure-from-Motion and Unsupervised Lifting.} 
Classical structure-from-motion methods exploit low-rank representations to recover 3D structure from 2D observations \cite{tomasi1992shape,bregler2000recovering}. More recent learning-based approaches, such as Deep NRSfM \cite{kong2019deep}, replace explicitly constructed shape bases with learned representations.

For single-frame unsupervised lifting, C3DPO \cite{novotny2019c3dpo} employs canonicalisation and equivariance constraints to learn consistent 3D shape representations, while PAUL \cite{wang2021paul} uses a Procrustean autoencoder with a constrained latent representation. These approaches demonstrate that meaningful 3D structure can be recovered without 3D supervision, although their architectural constraints
make it difficult to isolate the mechanisms responsible for successful reconstruction.

3D-LFM \cite{dabhi20243dlfm} introduced a transformer-based foundation model capable of lifting multiple categories of objects using 3D supervision. 2D-LFM \cite{dabhi20262dlfm} subsequently removed this requirement through correspondence-aware positional encodings, establishing the importance of keypoint correspondence for scaling unsupervised lifting. However, correspondence alone does not explain the inductive bias of unsupervised 2D to 3D lifting.

\paragraph{Large-Scale 3D Reconstruction.} 
Recent foundation models have demonstrated remarkable capabilities in monocular 3D reconstruction. VGGT \cite{wang2025vggt}, VGGT-$\Omega$ \cite{wang2026vggtomega}, and Depth Anything 3 \cite{lin2025depthanything3} recover scene geometry from RGB images, while SAM 3D \cite{chen2025sam3d} and SAM 3D Body \cite{yang2026sam3dbody} extend reconstruction to objects and articulated human bodies.
Despite their broader capabilities, these approaches differ from landmark-based lifting in both their inputs and reconstruction objectives. Recovering scene geometry or plausible 3D meshes does not necessarily imply accurate recovery of corresponding semantic keypoints. These models therefore provide a useful reference for the capabilities of modern 3D reconstruction systems, while sparse landmark lifting remains a distinct problem with different constraints and requirements.

\paragraph{Implicit Regularisation in Deep Linear Networks.} Deep linear networks have been extensively studied as a means of understanding optimisation and implicit regularisation in neural networks. Despite representing the same class of linear mappings as sufficiently wide shallow linear networks, their factorised parameterisation produces different optimisation dynamics. \citet{saxe2014exact} studied the dynamics analytically, while \citet{arora2019implicit} investigated the implicit regularisation induced by deep matrix factorisation.

Prior work has shown that deep factorisation can favour low-rank solutions under particular optimisation conditions, linking network depth to the spectral properties of the learned mapping. However, these results do not imply a universal equivalence between depth and explicit spectral regularisation, nor do they directly characterise the behaviour of deep linear networks under the ambiguous reprojection objectives used in unsupervised 2D-to-3D lifting.

This distinction motivates investigating whether the implicit bias of deep linear factorisation can account for successful lifting, and under which conditions this bias is sufficient to recover meaningful 3D structure.

\label{sec:Preliminaries}
\section{Preliminaries}

\subsection{Problem Formulation}
\label{sec:formulation}

For a given 2D shape, let $\mathbf{X} \in \mathbb{R}^{J \times 2}$ contain the image coordinates of its $J$ observed keypoints. The goal of 2D-to-3D lifting is to recover the corresponding 3D structure $\mathbf{Y} \in \mathbb{R}^{J \times 3}$ in a canonical coordinate frame. The keypoints are obtained through weak perspective projection via the following equation:

\begin{equation}
    \mathbf{X}^{\top} = s\mathbf{P}\mathbf{R}\mathbf{Y}^{\top},
    \qquad
    \mathbf{P} = [\mathbf{I}_2 \mid \mathbf{0}]
\end{equation}

where $s$ is the unknown scale, $\mathbf{R} \in SO(3)$ is the camera  rotation, where $SO(3)$ is the 3x3 rotation group, and $\mathbf{P}$ is the orthographic projection matrix.

A lifting model $f_\theta$ predicts $\hat{\mathbf{Y}} = f_\theta(\mathbf{X})$. Without 3D supervision, $f_\theta$ is trained by enforcing consistency between the input 2D keypoints and the 2D reprojection of the predicted 3D structure \cite{dabhi20262dlfm}:

\begin{equation}
    \mathcal{L}_{\mathrm{reproj}} =
    \min_{s,\mathbf{R}}
    \left\|
        \mathbf{X}^{\top}
        - s\mathbf{P}\mathbf{R}\hat{\mathbf{Y}}^{\top}
    \right\|_F^2
    \label{eq:lifting_loss}
\end{equation}
where $\mathcal{L}_{\mathrm{reproj}}$ is the squared reprojection error, $\|\cdot\|_F$ denotes the Frobenius norm, $\hat{\mathbf{Y}}=f_\theta(\mathbf{X})$ is the predicted 3D structure, and the minimisation over $s$ and $\mathbf{R}$ is performed using differentiable Procrustes alignment so that the network can focus on recovering 3D shape rather than camera orientation and scale.

\subsection{Linear Networks}
\label{sec:linear}

We define two types of linear networks for this problem: shallow and deep. A shallow linear network is defined as a direct linear mapping from the 2D input to the predicted 3D output:

\begin{equation}
    \hat{\mathbf{y}} = \mathbf{W}\mathbf{x},
    \qquad
    \mathbf{W} \in \mathbb{R}^{3J \times 2J}
\end{equation}

where $\mathbf{x}\in\mathbb{R}^{2J}$ and $\hat{\mathbf{y}}\in\mathbb{R}^{3J}$ are the flattened input and predicted output landmarks, respectively, and $\mathbf{W}\in\mathbb{R}^{3J\times 2J}$ is the learned linear mapping.

A deep linear network instead applies several linear transformations successively:

\begin{equation}
    \begin{aligned}
        \hat{\mathbf{y}} &=
        \mathbf{W}_1 \mathbf{W}_2 \cdots
        \mathbf{W}_n \mathbf{x}, \\
        \mathbf{W}_1 &\in \mathbb{R}^{3J \times d}, \\
        \mathbf{W}_{2}, \ldots, \mathbf{W}_{n-1} &\in \mathbb{R}^{d \times d}, \\
        \mathbf{W}_n &\in \mathbb{R}^{d \times 2J}
    \end{aligned}
    \label{eq:linear_network_definition}
\end{equation}
where $n$ denotes network depth, $d$ is the hidden dimension, and $\mathbf{W}_i$ represents the weight matrix of layer $i$.
Despite having multiple layers, the deep network is still a linear mapping since no nonlinear activations are introduced. Provided the hidden width is sufficiently large ($d \geq 2J$), both networks have the same functional capacity. Since the composition of linear transformations is itself linear, the deep network can also be collapsed into a single matrix:
\begin{equation}
    \mathbf{W}_{\mathrm{eff}}
    = \mathbf{W}_1 \mathbf{W}_2 \cdots \mathbf{W}_n
\end{equation}
where $\mathbf{W}_{\mathrm{eff}}$ is the effective matrix obtained by multiplying the weight matrices of all $n$ layers after training. This allows inference to be performed using a single matrix multiplication, regardless of the original network depth.
The factorisation changes how gradient updates to the parameters $\mathbf{W}_i$ affect the effective matrix $\mathbf{W}_{\mathrm{eff}}$. As a result, the implicit bias of the learned mapping $\mathbf{W}_{\mathrm{eff}}$ is a low-rank solution, very different from that of the shallow linear network \citep{arora2019implicit}. For scalar output, the effective matrix is a row vector and every nonzero mapping has rank one, so a preference for low rank cannot distinguish among them. 

\subsection{Explicit Regularisation and Low Rank Priors}
\label{sec:regularisation}

To investigate the low effective rank introduced by depth, we also consider shallow linear networks with explicit spectral regularisation. Motivated by \citet{2900728.2900822}, we consider a family of Schatten penalties directly on the shallow mapping $\mathbf{W}$:
\begin{equation}
\begin{aligned}
    \mathcal{L}_{\mathrm{total}}
    &= \mathcal{L}_{\mathrm{reproj}}
    + \lambda\|\mathbf{W}\|_{S_p}, \\
    \|\mathbf{W}\|_{S_p}
    &= \left(
        \sum_k \sigma_k(\mathbf{W})^p
    \right)^{1/p},
\end{aligned}
\label{eq:spectral_regularisation}
\end{equation}
where $\sigma_k(\mathbf{W})$ denotes the $k$-th singular value of $\mathbf{W}$, $p>0$ controls the spectral penalty, and $\lambda$ its strength. For $p=1$, this reduces to the nuclear norm, while $0<p<1$ increasingly favours solutions with a concentrated singular-value spectrum. For scalar-output networks, $\mathbf{W}$ has at most one nonzero singular value, and therefore $\|\mathbf{W}\|_{S_p}=\|\mathbf{W}\|_F$ for all $p>0$. Consequently, varying $p$ does not change the regularisation penalty in this setting. For multi-dimensional outputs, however, different values of $p$ impose different penalties on the singular-value spectrum. We select $p$ and $\lambda$ empirically for each dataset.

This formulation also connects to classical NRSfM methods, which recover 3D structure by minimising reprojection error subject to a low-rank constraint \cite{dai2012simple}. In particular, these methods often penalise the nuclear norm of a matrix containing the reconstructed 3D shapes:

\begin{equation}
    \mathcal{L}_{\mathrm{NRSfM}}
    = \mathcal{L}_{\mathrm{reproj}}
    + \mu \|\hat{\mathbf{Y}}_{\mathrm{all}}\|_*,
\end{equation}

where $\hat{\mathbf{Y}}_{\mathrm{all}}$ contains the reconstructed 3D shapes across observations, $\|\cdot\|_*$ denotes the sum of the singular values, and $\mu$ controls the strength of the low-rank penalty.

Although similar in form, our approach regularises the weights of the network rather than the reconstructed shapes directly. To see this distinction, consider $N$ observations and collect their flattened 2D and predicted 3D keypoints into matrices:

\begin{equation}
\begin{aligned}
    \mathbf{X}_{\mathrm{all}}
    &= [\mathbf{x}_1,\ldots,\mathbf{x}_N],\\
    \hat{\mathbf{Y}}_{\mathrm{all}}
    &= [\hat{\mathbf{y}}_1,\ldots,\hat{\mathbf{y}}_N].
\end{aligned}
\end{equation}
where $N$ is the number of observations, and $\mathbf{X}_{\mathrm{all}}\in\mathbb{R}^{2J\times N}$ and $\hat{\mathbf{Y}}_{\mathrm{all}}\in\mathbb{R}^{3J\times N}$ contain the flattened 2D inputs and predicted 3D shapes as columns, respectively.

To understand how this regularisation influences the reconstructed shapes, consider a fixed set of candidate 3D reconstructions $\hat{\mathbf{Y}}_{\mathrm{all}}$ and the corresponding 2D observations $\mathbf{X}_{\mathrm{all}}$. We can ask which linear mapping $\mathbf{W}$ best reproduces these reconstructions from the 2D inputs. Temporarily setting aside the Procrustes alignment, this can be expressed as a regularised least-squares problem:

\begin{equation}
    \mathbf{W}_{\mathrm{LS}}
    = \arg\min_{\mathbf{W}}
    \left\|
        \hat{\mathbf{Y}}_{\mathrm{all}}
        - \mathbf{W}\mathbf{X}_{\mathrm{all}}
    \right\|_F^2
    + \lambda_{\mathrm{LS}}\|\mathbf{W}\|_F^2.
\end{equation}
where $\mathbf{W}_{\mathrm{LS}}$ is the optimal linear weights under this least-squares objective, and $\lambda_{\mathrm{LS}}>0$ is the ridge regularisation strength.

Here, $\lambda_{\mathrm{LS}}>0$ is a ridge regularisation parameter, distinct from the spectral regularisation strength in \eqref{eq:spectral_regularisation}. This auxiliary problem is used to analyse the relationship between the inputs, reconstructions and learned mapping; it is not the objective used to train our unsupervised lifting model, which does not have access to 3D targets.

The regularised least-squares problem has a closed-form solution:

\begin{equation}
    \mathbf{W}_{\mathrm{LS}}
    = \hat{\mathbf{Y}}_{\mathrm{all}}
    \mathbf{X}_{\mathrm{all}}^\top
    \left(
        \mathbf{X}_{\mathrm{all}}
        \mathbf{X}_{\mathrm{all}}^\top
        + \lambda_{\mathrm{LS}}\mathbf{I}
    \right)^{-1}.
\label{eq:input_output_spectrum}
\end{equation}
where the inverse incorporates the ridge penalty $\lambda_{\mathrm{LS}}$. This expression shows that the learned linear weights depend on both the desired 3D reconstructions and the distribution of the 2D observations. To examine the spectral relationship, consider the singular value decomposition $\mathbf{X}_{\mathrm{all}}=\mathbf{U}\boldsymbol{\Sigma}\mathbf{V}^\top$, where the diagonal entries of $\boldsymbol{\Sigma}$ are the nonzero singular values $\sigma_k(\mathbf{X}_{\mathrm{all}})$. Substituting into \eqref{eq:input_output_spectrum} gives

\begin{equation}
\begin{aligned}
    \mathbf{W}_{\mathrm{LS}}
    &= \hat{\mathbf{Y}}_{\mathrm{all}}
    \mathbf{V}\mathbf{D}\mathbf{U}^\top,\\
    D_{kk}
    &= \frac{\sigma_k(\mathbf{X}_{\mathrm{all}})}
    {\sigma_k(\mathbf{X}_{\mathrm{all}})^2
    + \lambda_{\mathrm{LS}}}.
\end{aligned}
\end{equation}
where $\mathbf{X}_{\mathrm{all}}=\mathbf{U}\boldsymbol{\Sigma}\mathbf{V}^{\top}$ is the singular value decomposition of the input observations, and $\mathbf{D}$ is a diagonal matrix with entries determined by the input singular values and ridge penalty.

The singular values of the weights of the linear network are therefore determined jointly by the 3D reconstructions and the singular directions and values of the 2D inputs. Spectral regularisation of $\mathbf{W}$ consequently constrains the relationship between the input and output, rather than imposing a low-rank constraint directly on the reconstructed shapes as in classical NRSfM.

Importantly, the input and output distributions are not independent. Under the weak perspective projection model introduced in \eqref{eq:lifting_loss}, the observed 2D keypoints are obtained by projecting the underlying 3D structures under a camera rotation and scale. Different camera orientations can therefore produce different 2D observations of the same 3D shape, introducing variation into the input distribution that does not correspond to changes in the underlying structure.

This distinction is important when interpreting the stable rank of the reconstructed shapes. Since the learned mapping operates directly on the observed 2D coordinates, it may encode variation arising from camera motion rather than the underlying 3D structure. Such variation can increase the stable rank of the predicted shapes without necessarily improving their geometric reconstruction. Although Procrustes alignment in \eqref{eq:lifting_loss} accounts for camera rotation and scale during reprojection, it does not explicitly enforce camera-invariant 3D predictions. Consequently, a higher stable rank does not necessarily indicate greater structural complexity, as it may also reflect camera-dependent information retained by the learned linear network.

\section{Experiments}
\label{sec:experiments}
We compare deep linear and endpoint-activated networks against established nonlinear MLPs to investigate which architectural choices enable unsupervised 2D-to-3D lifting and why. We evaluate on Human3.6M and PASCAL3D+ \cite{6836101}, covering articulated human poses and diverse rigid object categories, respectively.
\subsection{Experimental Setup}
We train all linear networks and their non-linear variants using Adam with a learning rate of $10^{-3}$ and a batch size of 64, increasing the batch size to 1024 for Human3.6M and other large-scale datasets. Depths of 2 to 16 are ablated for deep linear networks. For PAUL, we use bottleneck dimensions of 4-8. C3DPO is trained with SGD and learning rate $10^{-3}$. Endpoint activated architectures are selected through depth and width ablations. For 2DLFM experiments, we use transformers with 16--20 layers, hidden dimensions of 256--512, and 8--16 attention heads, trained with a learning rate of $10^{-4}$ and a batch size of 1024. The 2D and 3D landmarks are independently normalised to be centred and have unit Frobenius norm:
\begin{equation}
    \mathbf{Z}_{\mathrm{norm}} =
    \frac{\mathbf{Z} - \bar{\mathbf{Z}}}
    {\|\mathbf{Z} - \bar{\mathbf{Z}}\|_F},
    \qquad \mathbf{Z} \in \{\mathbf{X}, \mathbf{Y}\}.
\end{equation}
with all landmarks visible during training. RGB foundation models are only scored on visible landmarks for fair comparison. All experiments are conducted on NVIDIA A100 and RTX 6000 Ada GPUs. We report reconstruction accuracy using normalised Procrustes Aligned Mean Per Joint Positional Error (PA-MPJPE), where lower is better. 

\begin{table}[t]
\centering
\caption{Comparison of single-category unsupervised lifting methods on PASCAL3D+ and Human3.6M. Results are reported as mean PA-MPJPE $\pm$ standard deviation. Parameter counts are per model.}
\label{tab:single_category_comparison}
\setlength{\tabcolsep}{3pt}
\resizebox{\columnwidth}{!}{%
\begin{tabular}{@{}lrrr@{}}
\toprule
Method & PASCAL3D+ & Human3.6M & \# Parameters \\
\midrule
C3DPO & $60.29 \pm 1.71$ & $39.01 \pm 2.92$ & 7.27M \\
PAUL & $27.84 \pm 1.57$ & $38.19 \pm 0.61$ & 1.418M \\
Deep Linear & $31.04 \pm 2.72$ & $39.62 \pm 0.41$ & \textbf{1.785K} \\
Endpoint Activations & $\mathbf{12.01 \pm 2.33}$ & $\mathbf{35.61 \pm 1.29}$ & 0.088M \\
\bottomrule
\end{tabular}
}%
\end{table}

\subsection{Are Architectural Bottlenecks Necessary?}
Existing unsupervised lifting approaches such as PAUL employ architectural bottlenecks to constrain their learned representations. We investigate whether such constraints are necessary by comparing PAUL against substantially simpler deep linear networks. As shown in Table~\ref{tab:single_category_comparison}, deep linear networks achieve comparable performance to PAUL on Human3.6M while using nearly 800 times fewer parameters. These results demonstrate that competitive unsupervised lifting does not inherently require explicit architectural bottlenecks. This motivates investigating whether the inductive bias required for successful lifting can instead emerge from depth alone.

\subsection{Does Depth Improve Unsupervised Lifting?}
\begin{figure}[t]
    \centering
    \includegraphics[width=\linewidth]{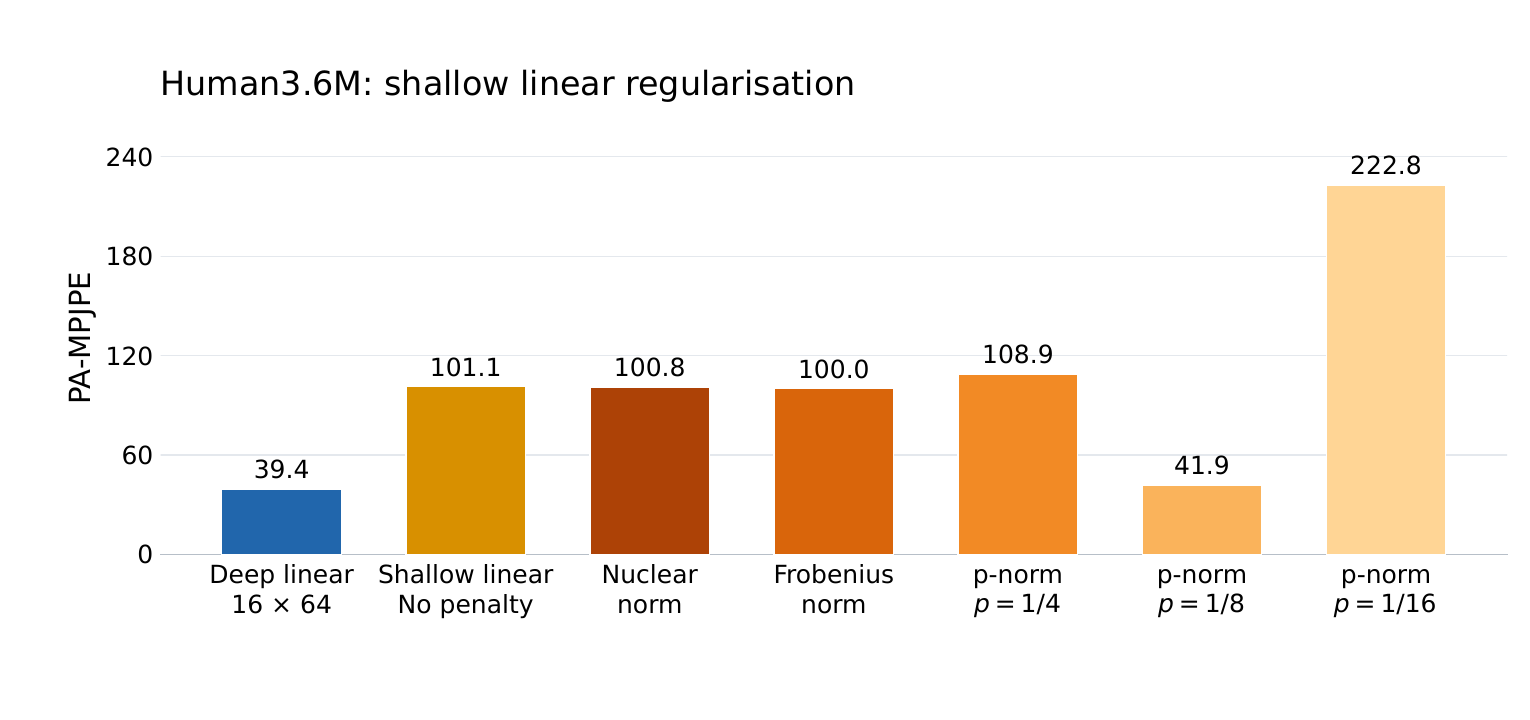}
    \caption{Comparison of shallow and deep linear networks on Human3.6M, including shallow networks trained with different explicit regularisers. The best regularisation strength is selected for each configuration. Appropriately chosen $p$-norm regularisation recovers much of the performance improvement obtained through depth, with $p=0.125$ performing best among the tested settings.}
    \label{fig:regulariser_comparison}
\end{figure}

We isolate the contribution of depth by comparing shallow and deep linear networks. Despite having identical representational capacity in the absence of restrictive bottleneck dimensions, deep linear networks achieve substantially better reconstruction accuracy. On Human3.6M, depth alone reduces PA-MPJPE by 57.5\% relative to a shallow linear mapping, as shown in Figure~\ref{fig:regulariser_comparison}. Since additional linear layers introduce no non-linear expressivity, this improvement must arise from the optimisation dynamics induced by the deep parameterisation rather than an increase in representational capacity.

To investigate this effect, we introduce explicit spectral regularisation to shallow linear networks. We find that appropriately selected $p$-norm regularisation can recover much of the performance gained through depth. However, this recovery is highly sensitive to the choice of $p$ and regularisation strength $\lambda$. In particular, nuclear norm regularisation and several other tested $p$-norm penalties fail to reproduce the same improvement, whereas $p=0.125$ and $\lambda=3.2\times10^{-11}$ performs best on Human3.6M among the evaluated configurations. This behaviour is consistent with the relationship between network depth, optimisation geometry, and implicit regularisation studied by \cite{sabanayagam2026optimizergeometrysetspace}. Together, these results suggest that the effectiveness of depth in unsupervised lifting arises, at least in part, from its implicit preference for spectrally concentrated solutions.

\subsection{Is Depth Alone Sufficient for Lifting?}
Despite their simplicity, deep linear networks achieve strong reconstruction performance, approaching that of substantially larger non-linear architectures. On Human3.6M, they achieve results commensurate with PAUL, achieving PA-MPJPE within $<1$ mm. These results are encouraging given that PAUL employs non-linear activations and explicit architectural bottlenecks, while requiring $\approx794$ times more parameters. This suggests that depth alone provides a powerful inductive bias for unsupervised lifting. However, a gap still remains between linear and non-linear approaches in PASCAL3D+.

We theorize that this limitation arises because linear lifters are restricted to recombining the variation present in the observed 2D landmarks. After centring across samples, the row space of the predicted 3D shapes is contained within that of the 2D inputs. Linear networks can only reshape the singular-value spectrum within this span, while nonlinear activations can introduce feature directions beyond it. This motivates introducing nonlinearities to enrich the input and output spectrum while retaining the useful spectral bias provided by depth.

\subsection{Is Non-Linearity Necessary?}
To incorporate the spectral flexibility of non-linearity while preserving the inductive bias of depth, we introduce endpoint-activated networks. Rather than placing activations throughout the network, we insert non-linear activations only at the beginning and end of an otherwise deep linear network: 
\begin{equation}
    \hat{\mathbf{y}} = f_{\mathrm{end}}(\mathbf{x})
    =
    \mathbf{W}_{1}\,
    \sigma\!\left(
        \underbrace{\mathbf{W}_{2}\cdots\mathbf{W}_{n-1}}
        _{\text{deep linear core}}\,
        \sigma(\mathbf{W}_{n}\mathbf{x})
    \right).
    \label{eq:endpoint_mlp}
\end{equation}
Here, $\sigma$ denotes the elementwise GELU activation \cite{hendrycks2023gaussianerrorlinearunits}, and the weight dimensions follow Eq \ref{eq:linear_network_definition}. This retains a spectrally biased linear core while allowing non-linear transformations of its input and output representations.

\begin{figure}[t]
    \centering
    \includegraphics[width=\linewidth]{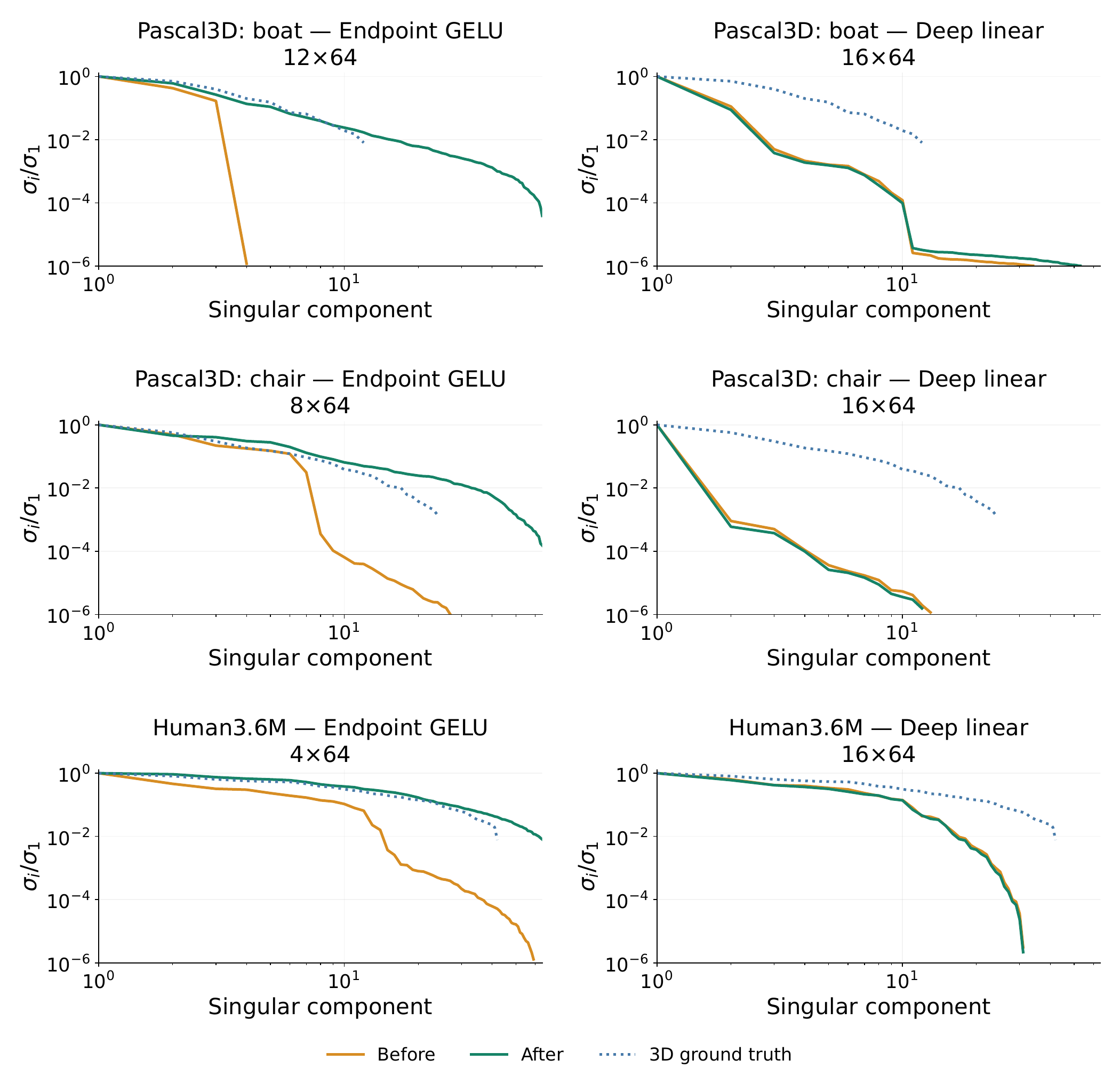}
    \caption{Comparison of singular value spectra of embedding per category before (orange) and after (green) the last activation of an endpoint activated network and the last linear layer of a deep linear network. The spectrum of ground truth is blue for comparison.}
    \label{fig:spectrum_before_and_after}
\end{figure}

Endpoint non-linearity allows spectral regularisation to act on an intermediate representation rather than directly constraining the final reconstructed 3D shapes. The final activation can transform a spectrally concentrated intermediate representation into an output with a different singular-value spectrum, potentially avoiding the restrictive low-rank preference imposed by purely linear lifting. Figure~\ref{fig:spectrum_before_and_after} shows this effect for boat and chair. It can be seen that deep linear networks provide spectral regularisation in all cases as expected -- including in the presence of endpoint activation. However, if the output shapes are not rank deficient, this spectral regularization is not useful. Deeper networks quickly truncate the output shapes' rank much more than desired, leading to high lifting errors. When a non-linear activation is present, the output of a deep-linear network is decoupled from the shape predictions. This allows for spectrally regularised outputs pre activation but with the non linear activation followed by projection, the 3D shape predictions retain their relatively flatter eigen spectrum -- closely matching the ground truth. This decoupling through the right non-linear activation is what we believe gives endpoint activated deep linear networks scope to improve over their deep-linear counterparts.

\begin{figure*}[t]
    \centering
    \includegraphics[width=\textwidth]{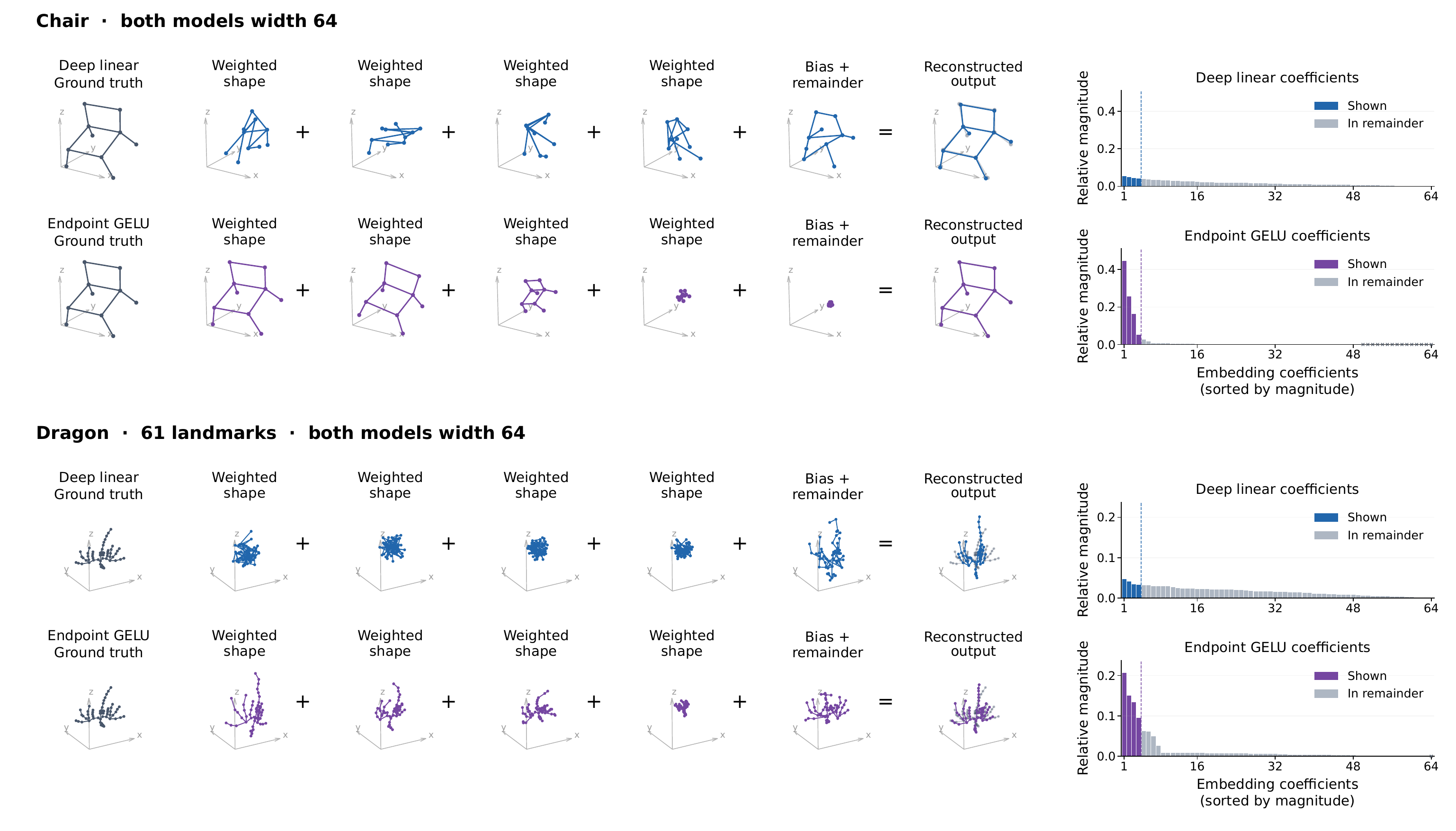}
    \caption{Both deep linear and endpoint activated networks produce the lifted shapes through a linear projection layer. We visualise the weight matrix for the final linear layers as the potential shape basis while considering the input to this linear layer as weights of the linear combination.}
    \label{fig:sparsity_instance}
\end{figure*}

The performance uplift in PASCAL3D+ can be attributed to this spectral regularisation in the embedding space encouraging sparsity of the output. This is observable in Figure~\ref{fig:sparsity_instance}. Two things are clear, (i) for the two categories visualised (chair and dragon) it can be seen that almost all basis shapes are used to get the output. Comparatively, Gelu provides sparse weights where to reconstruct a single instance only few basis shapes are required. Note that the eigenspectrum of the output shapes for reconstructing entire dataset however remains the same. (ii) The shape basis learned from where the lifted shape per instance differed drastically for two methods. With deep linear networks, the basis function dominantly encodes deformations which are difficult to visualise. With GeLU, the basis shapes dominates dragon and chair like structures which gets sparsely combined to generate the required 3D shape. We believe that as GeLu aggressively pushes negative inputs near zero positive numbers, the reconstructed shapes can be thought of as non-negative linear combination of the basis shapes with propensity towards sparse weights. Such modelling in NRSfM usualy corresponds to learning a sparse dictionary to generate object instances. 

The resulting architecture substantially improves reconstruction accuracy (Table \ref{tab:single_category_comparison}). On PASCAL3D+, endpoint activations reduce mean PA-MPJPE from $31.045$ to $12.01$, outperforming the tuned PAUL baseline by 56.9\%. On Human3.6M, they further reduce PA-MPJPE from $39.62$ to $35.61$, also outperforming PAUL. Remarkably, endpoint activations achieve these improvements using only 6.2\% of PAUL's parameters. Furthermore, the intermediate linear layers can be collapsed into a single linear mapping at inference, retaining the computational efficiency of the proposed architecture.

\paragraph{Extension to Foundation Models.} To test whether endpoint activations also benefit multi-category lifting, we replace the feed-forward networks in 2DLFM with depth-four endpoint activated networks. Table~\ref{tab:2dlfm_endpoint_comparison} shows that on PASCAL3D+, mean validation PA-MPJPE drops from 22.175 to 7.595, achieving state of the art results, and the error range shrinks from 26.391 to 0.180. On Human3.6M, mean PA-MPJPE decreases from 34.930 to 34.337. Table \ref{tab:foundation_comparison} shows the modification adds just $0.7\%$ to the model's parameter count. We do this to empirically demonstrate the potential of deep linear lifting for benefiting foundation models at little extra cost.

\begin{table}[t]
\centering
\caption{Validation PA-MPJPE of 2DLFM with unmodified FFN compared to replacing the FFN with an endpoint activated MLP.}
\label{tab:2dlfm_endpoint_comparison}
\resizebox{\columnwidth}{!}{%
\begin{tabular}{llrrr}
\toprule
Dataset & Model & Mean & Min & Max \\
\midrule
PASCAL3D+ & 2DLFM
  & 22.175 & 8.979 & 35.370 \\
& Endpoint 2DLFM (depth 4)
  & \textbf{7.595} & \textbf{7.505} & \textbf{7.685} \\
\midrule
Human3.6M & 2DLFM
  & 34.930 & 34.742 & 35.118 \\
& Endpoint 2DLFM (depth 4)
  & \textbf{34.337} & \textbf{33.798} & \textbf{34.876} \\
\bottomrule
\end{tabular}%
}
\end{table}

\begin{table}[t]
\centering
\caption{Comparison with multi-category unsupervised 2D landmark-based lifting (top) and RGB-based 3D supervised reconstruction models (bottom). RGB baselines use depth back-projection at 2D landmarks, except SAM3D, which uses its native predicted joints.}
\label{tab:foundation_comparison}
\setlength{\tabcolsep}{3pt}
\resizebox{\columnwidth}{!}{%
\begin{tabular}{@{}llrrr@{}}
\toprule
Method & Input & PASCAL3D+ & Human3.6M & \# Parameters \\
\midrule
2DLFM & 2D & $22.18 \pm 13.05$ & 34.90 & 9.765M \\
2DLFM + Endpoint & 2D & $\mathbf{7.60 \pm 0.13}$ & $\mathbf{34.30}$ & 9.832M \\
\midrule
VGGT-Omega & RGB & 126.84 & 75.34 & 1.144B \\
DepthAnythingV3 & RGB & 148.83 & 74.80 & 1.690B \\
VGGT & RGB & 118.42 & 56.92 & 1.257B \\
SAM3D Body & RGB & -- & 47.40 & 1.285B \\
SAM3D Object & RGB & 59.55 & -- & 1.8B \\
\bottomrule
\end{tabular}
}%
\end{table}

\subsection{Latency and Memory Usage}
Deep linear networks retain the inductive bias of depth while incurring the inference cost of a single linear layer. After training, the weight matrices can be multiplied together to recover the same lifting map, making inference cost independent of training depth. On Human3.6M, the resulting model has just 1,785 parameters, occupies approximately 7~kB in FP32, and lifts a set of 2D landmarks in 0.087~ms at batch size one on an RTX 6000 Ada GPU (Table \ref{tab:inference_speed}). The corresponding latency for 2DLFM is 51.25~ms under the same benchmark. Each linear lifter is trained for a fixed category and landmark layout, but its small footprint makes it practical to store multiple category-specific lifters on compute or memory-constrained devices.

\begin{table}[t]
\centering
\caption{Human3.6M inference speed on one RTX 6000 Ada GPU.
Latency uses batch one; throughput uses batch size $B$.
Loading, CPU preprocessing, and transfers are excluded.}
\label{tab:inference_speed}
\setlength{\tabcolsep}{3pt}
\resizebox{\columnwidth}{!}{%
\begin{tabular}{lrrrr}
\toprule
Model & Latency (ms) & Samples/s & $B$ & FLOPs/sample \\
\midrule
\textbf{Deep Linear}
  & 0.087 & 691.5M & 65,536 & $3.47{\times}10^{3}$ \\
\textbf{Endpoint Activations}
  & 0.153 & 277.3M & 65,536 & $1.75{\times}10^{5}$ \\
PAUL
  & 0.348 & 28.01M & 65,536 & $2.80{\times}10^{6}$ \\
C3DPO
  & 2.785 & 4.486M & 65,536 & $7.21{\times}10^{6}$ \\
2DLFM ($20\times256$)
  & 51.25 & 27,518 & 4,096 & $1.06{\times}10^{9}$ \\
VGGT-Omega
  & 58.39 & 45.08 & 64 & $1.41{\times}10^{12}$ \\
Original VGGT
  & 89.64 & 16.46 & 16 & $3.65{\times}10^{12}$ \\
Depth Anything 3
  & 92.88 & 12.46 & 16 & $5.36{\times}10^{12}$ \\
SAM3D Body
  & 122.11 & 36.49 & 64 & $\geq 1.94{\times}10^{12}$ \\
\bottomrule
\end{tabular}%
}
\par\smallskip
\parbox{\columnwidth}{\scriptsize
FLOPs count two operations per MAC and exclude elementwise,
nonlinear, and normalization operations. SAM3D Body has partial
operator coverage, so its count is a lower bound.}
\end{table}

\section{Conclusion \& Discussion}
Our experiments support three main findings. \textbf{Depth provides a helpful spectral inductive bias for unsupervised 2D-to-3D lifting.} A tuned spectral penalty recovers much of the gain from deep linear training in a shallow model. \textbf{Accurate 3D landmark recovery can require far fewer parameters than current architectures use.} Given 2D landmarks on Human3.6M, a 1,785-parameter linear lifter almost matches PAUL's accuracy and achieves lower landmark error than several billion-parameter RGB foundation models in our evaluation. This bias guides the design of endpoint activations, which retain a deep linear core and add just two nonlinear activations. On PASCAL3D+, endpoint activations achieve 12.01 mean PA-MPJPE (Table~\ref{tab:single_category_comparison}), and replacing 2DLFM's feed-forward blocks with endpoint activations reduce its mean validation error from 22.175 to 7.595 (Table~\ref{tab:2dlfm_endpoint_comparison}). Our results show that deep linear networks enable an understanding of the inductive bias required for 2D-to-3D lifting, laying the foundation for extremely efficient lifting networks. These compact lifting models can be considered state of the art in terms of per-parameter lifting performance. In doing so we challenge the need for architectural complexity in unsupervised 2D-to-3D lifting.

\section*{LLM Usage Statement}
We used OpenAI's ChatGPT to assist with grammatical refinement, clarity, and presentation of the manuscript, and OpenAI Codex to assist with coding and implementation. All AI-assisted writing and code were reviewed and validated by the authors, who take full responsibility for the accuracy, reproducibility, scientific claims, and integrity of the work.
{
    \small
    \bibliographystyle{ieeenat_fullname}
    \bibliography{main}
}

\clearpage
\setcounter{page}{1}
\maketitlesupplementary

\begingroup
\raggedbottom
\renewcommand{\thepage}{S\arabic{page}}
\setcounter{section}{0}
\setcounter{subsection}{0}
\setcounter{figure}{0}
\setcounter{table}{0}
\renewcommand{\thesection}{S\arabic{section}}
\renewcommand{\thefigure}{S\arabic{figure}}
\renewcommand{\thetable}{S\arabic{table}}
\renewcommand{\dbltopfraction}{.9}
\renewcommand{\textfraction}{.08}
\ifdefined\theHsection\renewcommand{\theHsection}{supp.\arabic{section}}\fi
\ifdefined\theHsubsection\renewcommand{\theHsubsection}{supp.\arabic{section}.\arabic{subsection}}\fi
\ifdefined\theHfigure\renewcommand{\theHfigure}{supp.\arabic{figure}}\fi
\ifdefined\theHtable\renewcommand{\theHtable}{supp.\arabic{table}}\fi
\newif\ifincludeshapeanalysis
\includeshapeanalysisfalse
\newif\ifextendedsparsity
\extendedsparsitytrue
\newcommand{\supplead}[1]{\par\smallskip\noindent\textbf{#1}\enspace}

\newcommand{\suppSameDepth}{4}
\newcommand{\suppSameWidth}{3}
\newcommand{\suppBoatLinear}{$16\times256$ (33.36)}
\newcommand{\suppBoatEndpoint}{$8\times64$ (12.86)}
\newcommand{\suppChairLinear}{$8\times256$ (28.82)}
\newcommand{\suppChairEndpoint}{$8\times256$ (9.99)}

\section{Overview}\label{supp:overview}
Depth and endpoint activations provide complementary benefits for
2D-to-3D lifting. We report depth and width ablations, test fewer landmarks
and Gaussian input noise, and describe PAUL and RGB-model evaluation.
Qualitative examples show where endpoint activations improve
challenging reconstructions.

\section{Which depth and width work best for each category?}\label{supp:sweep}
\supplead{Models and selection.}
Deep linear networks contain linear layers without activations. Endpoint
GELU applies GELU after the first and last hidden linear layers, followed
by a linear output layer. We use $L$ for the number of hidden linear layers,
including the input layer and excluding the output layer, and $w$ for their
width. We write each network as $L\times w$.
We select the lowest mean over five runs on Human3.6M and the lowest single-run
error in each PASCAL3D+ ablation. Only complete groups are used for
selection. Ties use smaller $L$, then smaller $w$. Bold marks the selected
result in each network family; rounded values can tie.

\supplead{Data and metric.}
Human3.6M has 17 landmarks; PASCAL3D+ has 6--12 per category.
The 2D and 3D landmarks are centred and scaled to unit Frobenius norm,
with masks for missing landmarks. Tables report normalised PA-MPJPE.
The training loss uses
2D reprojection, with 3D labels used for alignment. Validation 3D labels
select checkpoints and architectures. Alignment allows reflections and
scales predictions by the ratio of target and predicted Frobenius norms.

\begin{table*}[tp]
\centering

\footnotesize\setlength{\tabcolsep}{5pt}

\begin{tabular}{@{}lr*{9}{r}@{}}
\toprule
& & \multicolumn{9}{c}{Hidden depth $L$}\\
\cmidrule(l){3-11}
Family & Width $w$ & 1 & 2 & 4 & 6 & 8 & 10 & 12 & 14 & 16\\
\midrule
Deep linear & 8 & 42.35 & 45.35 & 48.95 & 45.90 & 47.43 & 48.02 & 48.03 & 50.44 & 53.13\\
 & 16 & 42.04 & 42.61 & 41.72 & 41.89 & 41.28 & 44.12 & 43.53 & 43.52 & 43.95\\
 & 32 & 57.31 & 71.27 & 39.90 & 40.55 & 41.18 & 40.09 & 41.77 & 40.54 & 40.65\\
 & 64 & 80.94 & 103.87 & 94.21 & 63.03 & 42.61 & 42.54 & 40.86 & 40.68 & \textbf{39.62}\\
 & 256 & 112.99 & 108.15 & 63.81 & 59.99 & 55.02 & 64.69 & 63.99 & 61.45 & 66.03\\
 & 512 & 104.75 & 70.38 & 55.58 & 51.01 & 52.60 & 59.40 & 56.88 & 58.33 & 62.90\\
 & 1024 & 121.25 & 73.59 & 56.63 & 55.32 & 57.37 & 57.29 & 57.51 & 60.44 & 73.27\\
 & 2048 & 87.43 & 68.57 & 60.63 & 59.53 & 60.23 & 78.47 & $40.97^{3/5}$ & $48.47^{2/5}$ & $\dagger$\\
\midrule
Endpoint GELU & 32 & --- & 40.55 & 38.56 & 43.04 & 42.92 & 44.51 & 46.36 & 47.13 & 50.43\\
 & 64 & --- & 42.44 & 37.61 & 37.29 & 38.12 & 39.47 & 41.06 & 42.51 & 45.16\\
 & 256 & --- & 58.09 & 49.53 & 35.94 & \textbf{35.61} & 36.33 & 38.50 & 36.59 & 38.39\\
\bottomrule
\end{tabular}

\caption{\textbf{Human3.6M depth and width ablations.}
Means use five independent training runs. Deep linear has 69 complete
settings, two incomplete settings (superscripts give $n/5$), and one
group with no valid score ($\dagger$). Ten archived fallback scores are
excluded. Endpoint GELU has 24 settings with five completed runs. Dashes mark
untested or unfinished endpoint settings; endpoint depth 1 is excluded.
Bold marks the lowest complete-group mean for each network family.}
\label{supp:tab:h36m}

\par\vspace{12pt}
\centering

\footnotesize\setlength{\tabcolsep}{3pt}

\begin{tabular}{@{}l*{12}{r}@{}}
\toprule
& \multicolumn{6}{c}{Deep linear: $L\in\{2,8,16\}$, $w\in\{64,256\}$} & \multicolumn{6}{c}{Endpoint GELU: $L\in\{4,8\}$, $w\in\{64,256,512\}$}\\
\cmidrule(lr){2-7}\cmidrule(l){8-13}
& \multicolumn{2}{c}{$L=2$} & \multicolumn{2}{c}{$L=8$} & \multicolumn{2}{c}{$L=16$} & \multicolumn{3}{c}{$L=4$} & \multicolumn{3}{c}{$L=8$}\\
Category & 64 & 256 & 64 & 256 & 64 & 256 & 64 & 256 & 512 & 64 & 256 & 512\\
\midrule
Aeroplane & 75.43 & 87.66 & 33.69 & \textbf{30.63} & 41.21 & 41.61 & 11.62 & 10.49 & \textbf{10.18} & 11.62 & 12.42 & $\dagger$\\
Bicycle & 76.45 & 30.41 & \textbf{20.92} & 25.24 & 21.48 & 33.87 & 4.10 & \textbf{3.57} & 3.83 & 4.52 & 3.66 & $\dagger$\\
Boat & 50.24 & 62.51 & 34.24 & 34.11 & 34.63 & \textbf{33.36} & 23.26 & 22.10 & 19.96 & \textbf{12.86} & 17.08 & $\dagger$\\
Bottle & 164.29 & 55.60 & 97.91 & \textbf{41.90} & 130.13 & 112.10 & \textbf{46.24} & 101.16 & 81.00 & 135.77 & 119.72 & $\dagger$\\
Bus & 62.00 & 63.19 & 20.94 & 37.56 & \textbf{18.56} & 21.60 & 82.57 & 83.16 & 62.93 & \textbf{12.53} & 38.17 & 51.92\\
Car & 49.11 & 45.43 & 28.68 & 33.01 & 28.02 & \textbf{26.95} & 27.50 & 11.54 & 13.50 & \textbf{9.72} & 11.34 & $\dagger$\\
Chair & 37.59 & 34.80 & 37.30 & \textbf{28.82} & 37.55 & 30.17 & 24.12 & 16.07 & 10.78 & 13.83 & \textbf{9.99} & $\dagger$\\
Dining table & 23.14 & 14.20 & \textbf{7.73} & 12.46 & 7.80 & 8.07 & 17.85 & 101.02 & 14.48 & 12.09 & 14.56 & \textbf{8.70}\\
Motorbike & 47.92 & 50.16 & 44.06 & \textbf{37.19} & 61.75 & 61.98 & 7.19 & 5.73 & 5.26 & 6.44 & \textbf{4.55} & $\dagger$\\
Sofa & 74.62 & 63.98 & 51.31 & 51.82 & 51.34 & \textbf{46.69} & 30.66 & 33.60 & 31.16 & 19.34 & 24.73 & \textbf{13.31}\\
TV monitor & 45.05 & 42.15 & 40.40 & \textbf{40.40} & 40.94 & 41.11 & 25.30 & 26.37 & 25.67 & 9.45 & 12.63 & \textbf{6.98}\\
\bottomrule
\end{tabular}

\caption{\textbf{PASCAL3D+ depth and width ablations.}
Column headings give $L$ and $w$. All 66 deep linear settings completed.
Endpoint GELU has 59 finite results and 7 numerical failures
($\dagger$), covering all 66 planned settings.
Each setting uses one training run. The main-paper comparison instead
reports means over repeated training runs.}
\label{supp:tab:pascal}

\end{table*}

\supplead{Training budgets.}
Human3.6M uses Adam, learning rate $10^{-4}$, weight decay $10^{-5}$,
batch size 1024, 13 epochs, and learning-rate scheduler patience 2.
Endpoint networks use dropout 0.1 after each hidden linear layer.
The PASCAL3D+ deep linear ablations use FP32, Adam at $10^{-3}$, no weight
decay, batch size 256, at most 30 epochs, scheduler patience 5, and early
stopping patience 8. The separate endpoint ablations use Adam at $10^{-3}$,
weight decay $10^{-5}$, batch size 64, dropout 0.1, at most 300 epochs, and
scheduler patience 30. They retain the saved mixed-precision training
procedure and numerical checks. Each score uses the checkpoint with the
lowest validation error. We use all available examples without subsampling
poses.

\supplead{Best depth and width by category.}
On Human3.6M, $16\times64$ deep linear achieves $39.616\pm0.412$ and
$8\times256$ endpoint GELU achieves $35.610\pm1.288$ (mean and sample
standard deviation over five runs). Endpoint GELU lowers the selected mean by 10.1\%.
On PASCAL3D+, endpoint GELU has a lower selected error in 9 of
11 categories. Boat selects
\suppBoatLinear{} versus \suppBoatEndpoint{}; chair selects \suppChairLinear{} versus \suppChairEndpoint{}.
PASCAL3D+ depths agree in \suppSameDepth{} categories and widths in \suppSameWidth{}. These are the best settings within the tested grids.

\subsection{Discussion: depth and width with endpoint activations}\label{supp:nonlinearity}
The ablations show how the preferred depth and width vary by category (Tables~\ref{supp:tab:h36m} and~\ref{supp:tab:pascal}). Human3.6M selects $16\times64$ deep linear and $8\times256$ endpoint GELU. On PASCAL3D+, the selected depth decreases in 7 categories and stays the same in 4 categories. Width decreases for boat, bottle, and car. Width increases for aeroplane, bicycle, dining table, sofa, and TV monitor. Width stays unchanged for bus, chair, and motorbike. The PASCAL3D+ selections use each family's own grid and training budget, with endpoint depths limited to four and eight. The range of preferred depths and widths supports choosing the architecture per category. We believe this to be due to the non-linearities allowing a stronger low rank regularisation to be performed due to the rank preserving effects of activations in figure \ref{fig:spectrum_before_and_after}

\section{Does the advantage of depth decrease with joint count?}\label{supp:joints}
We retrain shallow and deep linear networks on the same retained landmarks.
For each joint count $J$, we report relative error,
\[
 E=\frac{1}{N}\sum_{i=1}^{N}
 \frac{\|\mathbf{M}_i\odot(s_i\widehat{\mathbf{Y}}_i\mathbf{R}_i^\top-\mathbf{Y}_i)\|_F}
 {\|\mathbf{M}_i\odot\mathbf{Y}_i\|_F}.
\]
Here $\widehat{\mathbf{Y}}_i$ and $\mathbf{Y}_i$ are the predicted and
ground-truth 3D landmarks. The binary mask
$\mathbf{M}_i\in\{0,1\}^{J\times3}$ is one for observed landmarks and zero
otherwise, repeated across the three coordinates. $\mathbf{R}_i \in \mathbb{R}^{3\times3}$ and $s_i$
are the Procrustes rotation and scale, and $N$ is the number of examples.
Predictions and targets are centred using the retained observed landmarks.
Lower error is better. Dividing by the target Frobenius norm avoids the
change in mean per-joint error caused by normalising different numbers
of landmarks.

\begin{figure*}[p]
\centering
\includegraphics[width=\linewidth,height=.82\textheight,keepaspectratio]{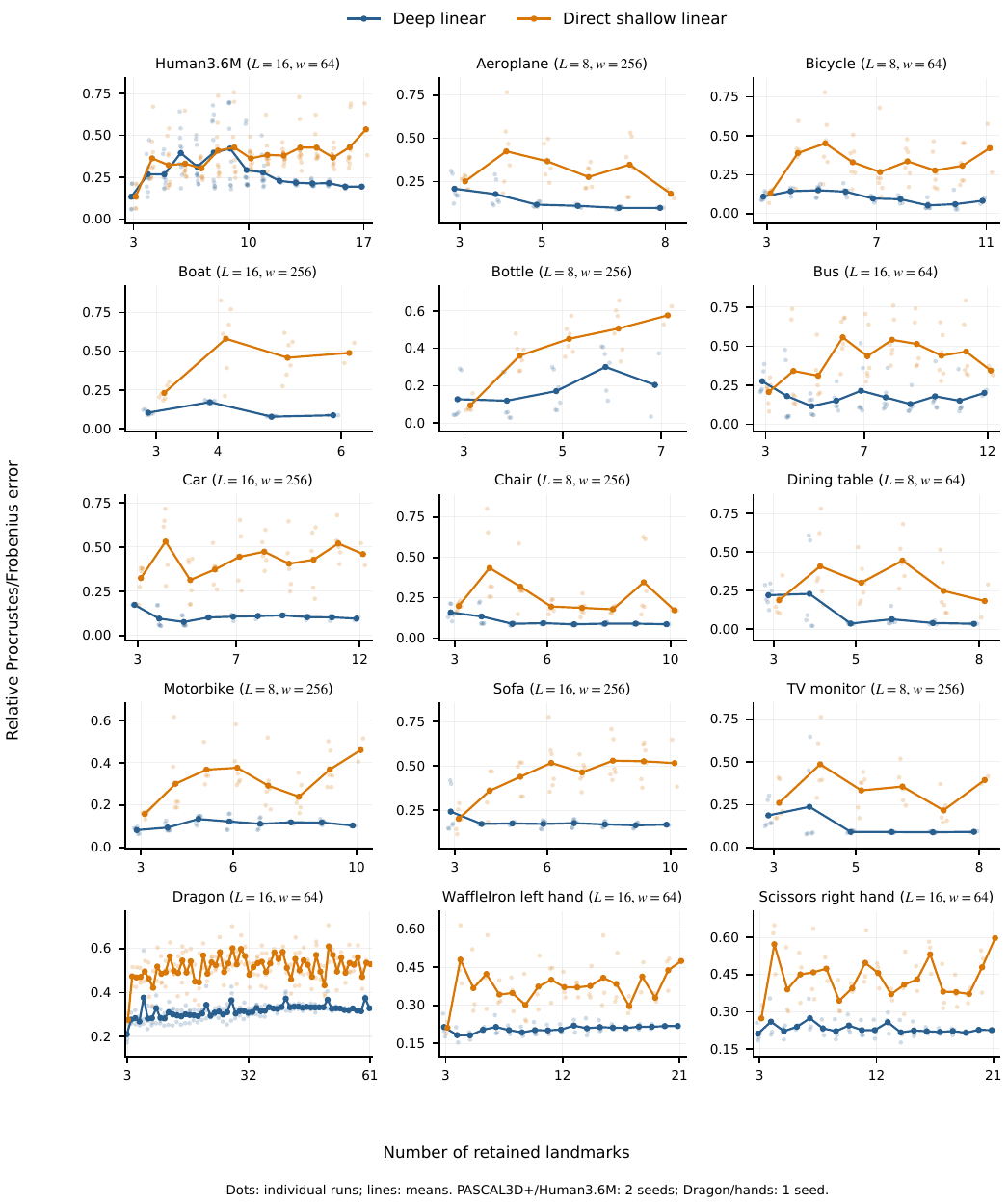}
\caption{\textbf{Shallow and deep linear lifting with fewer landmarks.}
Human3.6M and all eleven PASCAL3D+ categories. Blue is deep linear;
orange is direct shallow linear. Lines show mean relative error at each
joint count; faint dots show individual runs. Small horizontal offsets
separate the two networks at each integer count. Each panel has its own
vertical scale.}
\label{supp:fig:joints}
\end{figure*}

\supplead{Landmark subsets and retraining.}
For Human3.6M, we sample five random sequences of landmark subsets, each
covering every $J=3,\ldots,17$. For PASCAL3D+, we sample three sequences,
each covering every $J=3,\ldots,J_{\rm full}$.
The subsets are nested within each dataset: each larger subset contains
the smaller one. Every network is retrained for each subset.
The same landmark indices are used for the 2D input, 3D scoring, and
alignment. We select landmarks before centring and scaling to unit
Frobenius norm.

\supplead{Architecture ablations.}
We compare all six settings $L\in\{4,8,16\}$ and $w\in\{64,256\}$
at the smallest, middle, and full landmark counts.
We select $8\times256$
for PASCAL3D+ and $16\times64$ for Human3.6M. These architectures are
then fixed across all subsets. Two independent training runs per layout
provide 1,156 runs across the deep and shallow networks. Landmark subsets
are shared across networks; training runs use independent initialisations. Both networks use FP32, Adam,
weight decay $10^{-5}$, no dropout, and no explicit $p$-norm penalty.
Human3.6M uses 13 epochs, batch size 1024, learning rate $10^{-4}$,
and scheduler patience 2. PASCAL3D+ uses 300 epochs, batch size 64,
learning rate $10^{-3}$, and scheduler patience 30.

\supplead{Benefit of depth.}
Deep linear outperforms shallow linear at the full landmark count on
Human3.6M and every PASCAL3D+ category (Figure~\ref{supp:fig:joints}).
Full-layout deep/shallow errors are 0.1944/0.5362 on Human3.6M,
0.0784/0.4889 on boat, and 0.0854/0.1720 on chair.
This supports depth as an effective bias across human poses and object
categories. The benefit varies with the landmarks: shallow linear performs
better at six and seven joints on Human3.6M, with similar errors at three
(0.1342/0.1348). Three-point Procrustes alignment can yield near-zero error
without constraining the unobserved shape; larger layouts provide the more
informative comparison.

\clearpage
\twocolumn[{
\begin{minipage}{\textwidth}
\section{Baseline ablations and inference}\label{supp:baselines}
\centering
\small\setlength{\tabcolsep}{7pt}

\begin{tabular}{@{}rlrr@{}}
\toprule
Bottleneck & Initialisation & Learning rate & Normalised PA-MPJPE\\
\midrule
32 & Kaiming uniform & $10^{-4}$ & $42.11\pm0.20$\\
8 & Kaiming uniform & $10^{-4}$ & $42.67\pm1.18$\\
8 & Xavier uniform & $10^{-4}$ & $39.17\pm0.25$\\
4 & Xavier uniform & $10^{-4}$ & $39.71\pm0.34$\\
8 & Xavier uniform & $10^{-3}$ & \textbf{27.84}\,$\pm$\,\textbf{1.57}\\
\bottomrule
\end{tabular}

\captionsetup{hypcap=false}
\captionof{table}{\textbf{PASCAL3D+ PAUL ablations.}
Normalised PA-MPJPE, with mean and sample standard deviation over three
training runs. Each run averages the eleven categories equally.
All settings use the final checkpoint at 90 epochs.
Bold marks the selected configuration.}
\label{supp:tab:paul}
\end{minipage}
\vspace{12pt}
}]

\subsection{PAUL ablations and selection}\label{supp:paul}
We use the project PAUL implementation: a 2D encoder with widths
1024, 512, and 256, followed by a bottleneck and a mirrored 3D decoder.
It uses ReLU and encoder dropout 0.5. Inputs are centred, normalised,
and sign flipped. Training uses orthographic 2D
reprojection MSE, without the full Procrustean 3D autoencoder objective.
We use Adam, no weight decay, FP32, gradient clipping at 10, and batch
sizes 64 on PASCAL3D+ and 1024 on Human3.6M. For 90-epoch runs, the
learning rate decreases by a factor of ten at epochs 60 and 80.
We evaluate the final checkpoint at the stated epoch. The 3D labels are
used for scoring and configuration selection after training.

Table~\ref{supp:tab:paul} shows the value of tuning the PAUL baseline
on PASCAL3D+. Changing Kaiming to Xavier uniform
at bottleneck 8 reduces error from 42.67 to 39.17. Bottleneck 4 gives
39.71. Increasing the learning rate to $10^{-3}$ at bottleneck 8 gives
27.84. We select bottleneck 8, Xavier uniform, and learning rate $10^{-3}$
by the lowest mean over three runs, with equal weight for each category.

On Human3.6M, the selected PAUL configuration uses bottleneck 32, Kaiming
uniform, and learning rate $10^{-4}$ for 90 epochs ($38.19\pm0.61$).
The bottleneck-8 runs use 30 epochs: $46.99\pm2.78$ with Kaiming uniform
at $10^{-4}$ and $44.11\pm1.76$ with Xavier uniform at $10^{-3}$
(mean and sample standard deviation over three runs). Selection is over
the complete training configuration, including the epoch budget.

\subsection{RGB-model inference}\label{supp:rgb}
We use the official pretrained checkpoints without fine-tuning, with one
RGB image per prediction and each model's preprocessing. VGGT uses its
518-pixel crop, VGGT-$\Omega$ its 416-pixel preprocessing, and Depth
Anything 3 the \texttt{DA3NESTED-GIANT-LARGE} checkpoint at resolution 504.
The lifters receive 2D landmarks. For dense RGB geometry, we use the same
known 2D landmarks as pixel correspondences and transform them with the
image resize and crop. This removes 2D detector error from the comparison.
Ground-truth 3D landmarks enter only alignment and scoring. Dense geometry
gives surface points, which need not coincide with anatomical joint centres.

For VGGT and VGGT-$\Omega$, we obtain 3D landmarks from predicted
depth and predicted cameras at the provided pixel locations.
Depth Anything 3 also uses predicted cameras on PASCAL3D+.
On Human3.6M, it lifts predicted depth along rays from the known camera
calibration, including distortion correction.

SAM3D Objects receives a rectangular prompt enclosing the provided 2D
landmarks with a 5\% margin. We use its reconstructed mesh and estimated
camera, taking the first positive ray--mesh intersection at each landmark.
We provide no ground-truth segmentation, CAD model, or camera, and do not
fill missing intersections. SAM3D Body uses the full image as the person
box and returns named 3D joints. Its Human3.6M comparison uses the twelve
corresponding limb joints. In the Human3.6M panels of
Figures~\ref{supp:fig:limitations} and~\ref{supp:fig:qualitative}, all
networks are scored on those same twelve joints.

We use the same centring, normalisation, and Procrustes alignment, with
scale $s$ and rotation $\mathbf{R}$ allowing reflections. PASCAL3D+
evaluation requires predictions for all project landmarks, including
occluded landmarks; missing predictions remain unscorable. This protocol
fixes landmark correspondences and scoring across the comparison, with
each method using the input and camera information stated above.

\clearpage
\twocolumn[{
\begin{minipage}{\textwidth}
\section{Robustness to 2D landmark noise}\label{supp:noise}
\centering
\includegraphics[width=\linewidth]{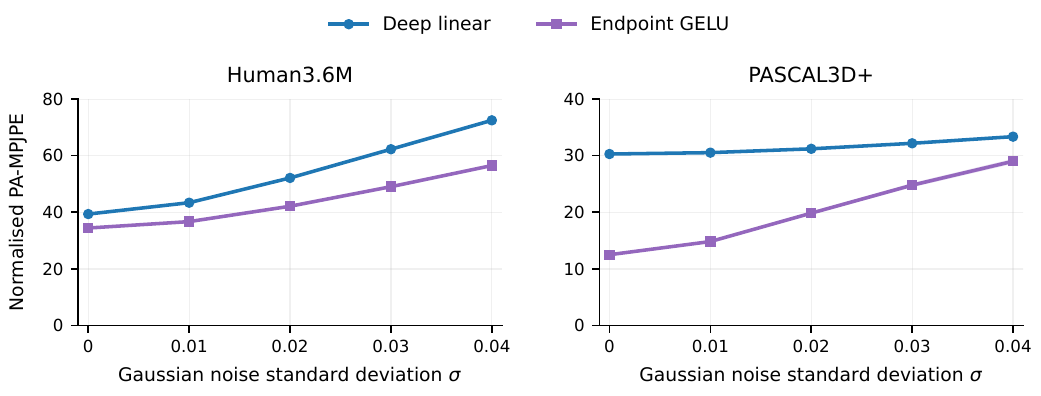}
\captionsetup{hypcap=false}
\captionof{figure}{\textbf{Robustness to Gaussian noise in 2D landmarks.}
Blue is deep linear and purple is endpoint GELU. Lines show normalised
PA-MPJPE; bands show one standard deviation over ten paired noise draws
at each nonzero $\sigma$. Clean inputs are evaluated once. PASCAL3D+
gives equal weight to all eleven categories. Each curve uses one fixed,
clean-selected checkpoint per category, rather than averaging training runs.}
\label{supp:fig:noise}
\end{minipage}
\vspace{12pt}
}]
\supplead{Protocol.}
Following the Gaussian noise levels in the 2D-LFM supplementary material,
we test $\sigma\in\{0,0.01,0.02,0.03,0.04\}$ on the full validation sets.
We use the clean-selected architectures from Section~\ref{supp:sweep}.
Independent zero-mean noise is added to observed 2D coordinates after
normalisation, without further centring or scaling. Both networks receive
the same noise draws, with masks and 3D targets fixed.

\supplead{Results.}
Mean error increases steadily across the tested noise levels
(Figure~\ref{supp:fig:noise}). Endpoint GELU retains lower mean error on
both datasets throughout. On Human3.6M, the increase at $\sigma=0.04$ is
22.06 for endpoint GELU versus 33.09 for deep linear. On PASCAL3D+, deep
linear is less sensitive: its mean increases by 3.07 versus 16.50 for
endpoint GELU, whose final error is still lower (29.01 versus 33.35).

\clearpage
\twocolumn[{
\begin{minipage}{\textwidth}
\section{Limitations}\label{supp:limitations}
\centering
\includegraphics[width=\linewidth]{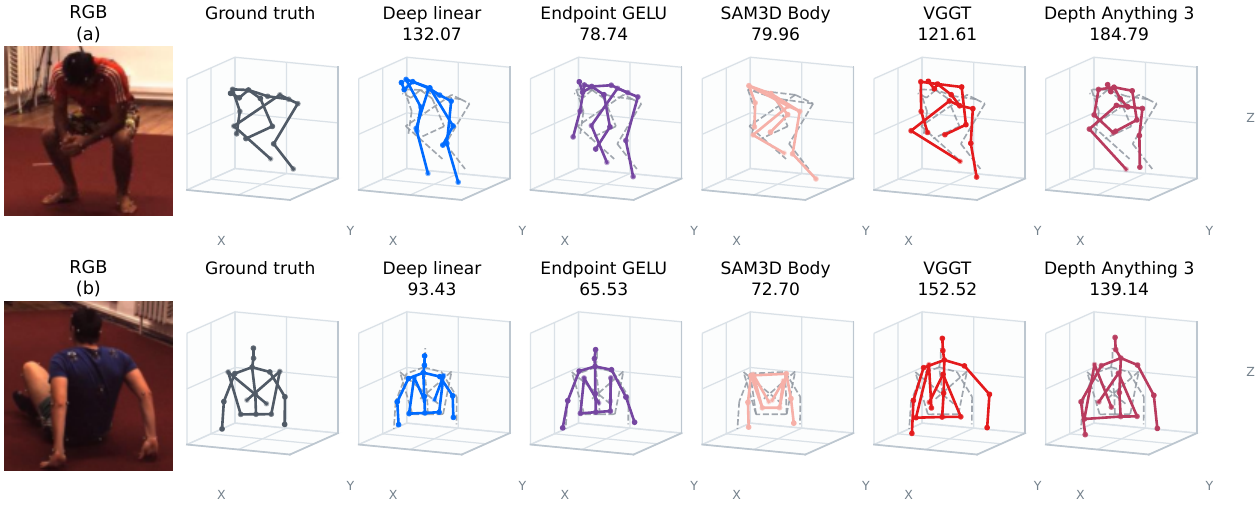}
\captionsetup{hypcap=false}
\captionof{figure}{\textbf{Human3.6M failure cases.}
Two poses where endpoint GELU improves on deep linear. Grey dashed
skeletons show ground truth. Numbers are normalised PA-MPJPE
on the same 12 limb joints; lower is better. SAM3D Body predicts 12 joints;
the other networks show all 17. All predictions use the same Procrustes
alignment, allowing reflections, and the same view and scale within each
row. Deep linear and endpoint GELU receive 2D landmarks. SAM3D Body
receives RGB. VGGT uses predicted depth and cameras with known 2D
landmark correspondences. Depth Anything 3 uses known 2D landmarks
and camera calibration.}
\label{supp:fig:limitations}
\end{minipage}
\vspace{12pt}
}]
Figure~\ref{supp:fig:limitations} shows two seated Human3.6M poses where
endpoint activations improve reconstruction over deep linear. On the
same 12 limb joints, the first pose has errors
132.07 for deep linear, 78.74 for endpoint GELU, and 79.96 for SAM3D Body.
The second has errors 93.43, 65.53, and 72.70, respectively.
These cases illustrate the value of limited non-linearity for poses that
deep linear reconstructs less accurately.
VGGT and Depth Anything 3 do not consistently improve on deep linear
across these two poses.

\newpage %
Deep linear uses $L=16,w=64$; endpoint
GELU uses $L=8,w=256$.
Figure~\ref{supp:fig:qualitative} also compares endpoint GELU and deep
linear with the RGB-based models on PASCAL3D+ and Human3.6M.

\begin{figure*}[p]
\centering
\includegraphics[width=\linewidth]{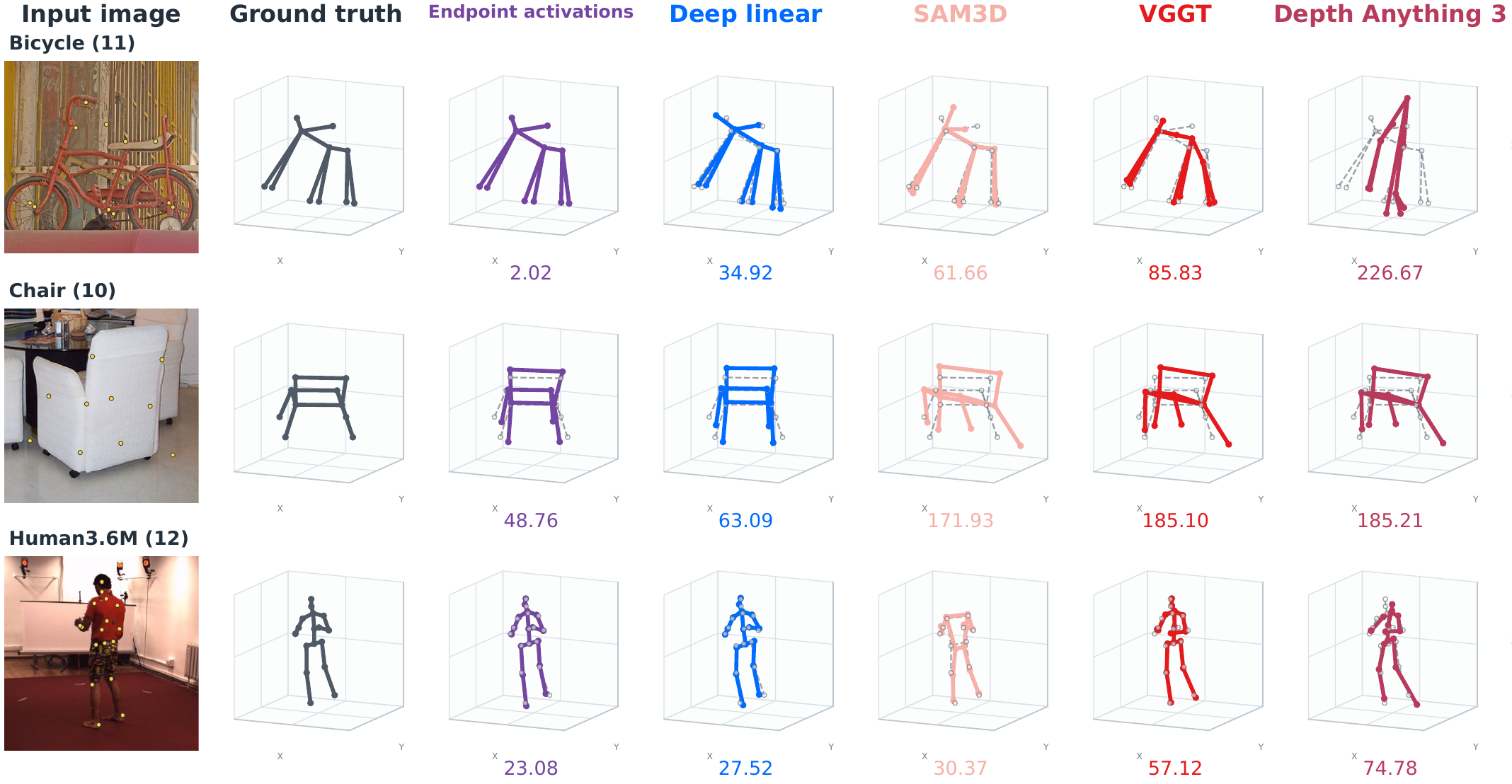}
\caption{\textbf{Qualitative comparisons with endpoint GELU.}
Purple is endpoint GELU, blue is deep linear, and red shows SAM3D, VGGT,
and Depth Anything 3. Grey dashed skeletons show ground truth. Numbers
are normalised PA-MPJPE; parentheses give the number of
scored landmarks. Each row uses the same landmarks, Procrustes alignment,
view, and scale. PASCAL3D+ uses the available landmarks; Human3.6M uses
the twelve shared limb joints. SAM3D denotes Objects on PASCAL3D+ and
Body on Human3.6M. Lifters receive 2D landmarks; RGB geometry uses known
2D correspondences. VGGT uses predicted cameras. Depth Anything 3 uses
predicted cameras on PASCAL3D+ and known camera calibration on Human3.6M.}
\label{supp:fig:qualitative}
\end{figure*}

\ifincludeshapeanalysis
\clearpage
\section{Do Human3.6M poses use a larger fraction of the shape basis?}\label{supp:sparse}
The saved comparison with fixed architectures reports deep-linear to
endpoint changes of $39.616\to35.610$ on Human3.6M and
$42.451\to25.959$ on PASCAL3D+, reductions of 10.1\% and 38.8\%, respectively.
The Pascal values are equally weighted means over all eleven categories,
using a common $6\times512$ endpoint architecture trained separately per
category and a $16\times64$ linear reference. Human3.6M uses endpoint
$8\times256$. These fixed-architecture aggregates differ from selecting a
separate depth and width for each category. We ask whether the smaller human-pose
gain accompanies less concentrated coefficients in these trained networks.

\supplead{Measuring concentration.}
The trained coordinate head gives
$\widehat y=b+\sum_{j=1}^w h_jv_j$. We account for learned column scales using
$a_j=|h_j|\|v_j\|_2$, sort magnitudes separately within each example, and define
\[
 C(k)=\frac{\sum_{j=1}^k a_{(j)}}{\sum_{j=1}^w a_{(j)}},\qquad
 k_{90}=\min\{k:C(k)\geq0.9\}.
\]
A zero column contributes no mass; zero-total-mass examples have undefined
$C$ and would be reported separately. None occurs in these checkpoints'
validation examples. The output bias is excluded from coefficient mass and retained in
every reconstruction. This convention is invariant to reciprocal channel
rescaling, but not to arbitrary changes of learned dictionary basis.
Figure~\ref{supp:fig:sparse} shows the concentration curves and accuracy
gains; Table~\ref{supp:tab:k90} gives the corresponding $k_{90}$ values.

\begin{figure*}[p]
\centering

\includegraphics[width=\linewidth,height=.82\textheight,keepaspectratio]{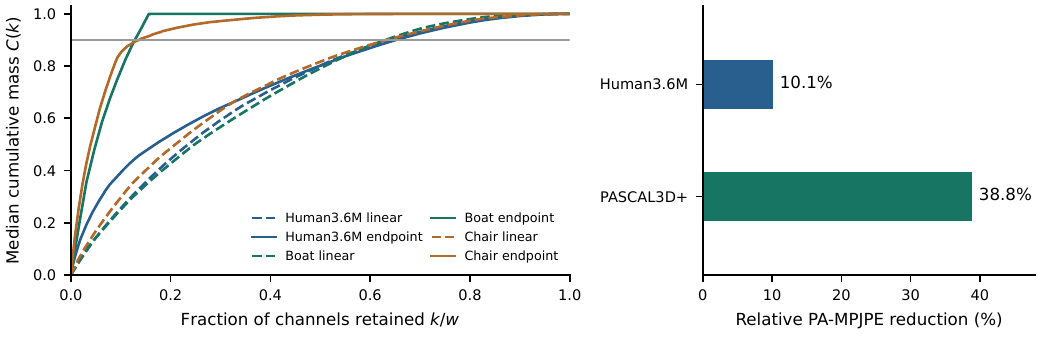}
\caption{\textbf{Coefficient concentration and endpoint accuracy gain.}
Left: pointwise median $C(k)$ over 64 deterministic, evenly spaced saved
selection examples per category and model. Solid lines are endpoint GELU;
dashed lines are deep linear. These curves use a small set of examples.
Right: error reductions from the separate comparison with fixed
architectures described above.}
\label{supp:fig:sparse}

\end{figure*}

\begin{table*}[tp]
\centering

\small\setlength{\tabcolsep}{10pt}

\begin{tabular}{@{}llrr@{}}
\toprule
Dataset & Family & Median $k_{90}$ [Q1, Q3] & Median $k_{90}/w$\\
\midrule
Human3.6M & Linear & 41 [41, 42] & 64.1\%\\
Human3.6M & Endpoint GELU & 167 [159.75, 171.25] & 65.2\%\\
Boat & Linear & 41 [41, 41] & 64.1\%\\
Boat & Endpoint GELU & 9 [3, 9] & 14.1\%\\
Chair & Linear & 41 [41, 41] & 64.1\%\\
Chair & Endpoint GELU & 35.5 [27, 46.25] & 13.9\%\\
\bottomrule
\end{tabular}

\caption{\textbf{Per-example 90\% contribution-mass counts.}
Median and interquartile range across the same 64 saved examples per model.
Human3.6M/boat/chair endpoint architectures are $8\times256$/$12\times64$/
$8\times256$. All three linear models are $16\times64$. The pairs share observations but differ in architecture
and historical recipe.}
\label{supp:tab:k90}

\end{table*}

\supplead{Interpretation.}
For the illustrated endpoint checkpoints, the median fraction required is
65.2\% on Human3.6M, 14.1\% on boat and 13.9\% on chair. The corresponding
linear fractions are all 64.1\%. Endpoint contributions are therefore more
concentrated for the two object checkpoints, motivating the full-validation
analysis below. This comparison uses individual checkpoints: the retained
Human3.6M endpoint scores 34.435 and its historical $16\times64$ linear
reference scores 39.372. The architecture ablation above uses five-run
means, with a best endpoint mean of 35.610.

\supplead{A full-population check.}
We also use the saved contribution Hoyer statistic,
$H(a)=(\sqrt w-\|a\|_1/\|a\|_2)/(\sqrt w-1)$, averaged over all usable
validation examples for each checkpoint. Larger values mean more concentrated
contributions. The accompanying output-truncation measurement retains each
example's largest $a_j$ and its original signed coefficients, without fitting
a new basis. Table~\ref{supp:tab:population} reports these population results.

\clearpage
\supplead{Results on all validation examples and output truncation.}
These measurements use all 550,644 Human3.6M and 11--287 PASCAL3D+
validation examples per category. Each network uses the best saved training run
from its experiment: linear $16\times64$ throughout, endpoint with
category-specific architectures, separate from Fig.~\ref{supp:fig:sparse}'s
fixed-architecture accuracy bars.

\begin{table*}[tp]
\centering

\small\setlength{\tabcolsep}{7pt}\renewcommand{\arraystretch}{1.05}

\begin{tabular}{@{}lrrrrrr@{}}
\toprule
& \multicolumn{2}{c}{Dictionary width $w$} & \multicolumn{2}{c}{Mean Hoyer} & \multicolumn{2}{c}{Tested $k/w$, SSE $\leq5\%$}\\
\cmidrule(lr){2-3}\cmidrule(lr){4-5}\cmidrule(l){6-7}
Category & Linear & Endpoint & Linear & Endpoint & Linear & Endpoint\\
\midrule
Human3.6M & 64 & 256 & 0.233 & 0.393 & 64/64 & 64/256\\
Aeroplane & 64 & 512 & 0.201 & 0.702 & 32/64 & 64/512\\
Bicycle & 64 & 512 & 0.238 & 0.740 & 32/64 & 64/512\\
Boat & 64 & 64 & 0.224 & 0.758 & 32/64 & 16/64\\
Bottle & 64 & 64 & 0.274 & 0.576 & 32/64 & 16/64\\
Bus & 64 & 64 & 0.204 & 0.790 & 32/64 & 8/64\\
Car & 64 & 64 & 0.198 & 0.818 & 32/64 & 16/64\\
Chair & 64 & 256 & 0.280 & 0.716 & 32/64 & 32/256\\
Dining table & 64 & 64 & 0.234 & 0.859 & 32/64 & 4/64\\
Motorbike & 64 & 512 & 0.261 & 0.731 & 32/64 & 64/512\\
Sofa & 64 & 512 & 0.249 & 0.698 & 32/64 & 64/512\\
TV monitor & 64 & 64 & 0.198 & 0.773 & 32/64 & 8/64\\
\bottomrule
\end{tabular}

\caption{\textbf{Contribution concentration on full validation examples.}
Smallest \emph{tested} counts giving aggregate reconstruction SSE $\leq5\%$
of full-prediction energy, with bias retained. Counts are $0,1,2,4,8,16,32,64,$
$128,256,512$, up to model width. These are coarse thresholds for output
reconstruction SSE; PA-MPJPE measures accuracy against ground truth.}
\label{supp:tab:population}

\end{table*}

Endpoint predictions can be reconstructed with a smaller fraction of their
channels: Human3.6M reaches the threshold at 64/256 channels versus linear's
64/64, and PASCAL3D+ endpoints use 6.25--25\%. Contribution concentration
also captures structure beyond exact zeros. On Human3.6M, only 0.304\% of
endpoint coefficients are zero, while its Hoyer statistic is higher than
linear's (0.393 versus 0.233).

\ifextendedsparsity
\section{How do activation, depth and width change coefficient sparsity?}\label{supp:extra}
\supplead{Measured activation comparisons.}
Two retained endpoint pairs match $6\times512$, training initialisation, and the original
Pascal recipe. The checkpoints come from different execution environments.
Statistics use all 115 bicycle/152 boat validation examples.
Table~\ref{supp:tab:activation} compares sparsity and accuracy for these
saved models.

\begin{table*}[tp]
\centering

\small\setlength{\tabcolsep}{8pt}
\begin{tabular}{@{}llrrr@{}}
\toprule
Category & Activation & Exact zeros (\%) & Mean Hoyer & Normalised PA-MPJPE\\
\midrule
Bicycle & GELU & 74.02 & 0.701 & 3.335\\
 & ReLU & 77.15 & 0.706 & 3.637\\
Boat & GELU & 84.38 & 0.772 & 9.757\\
 & ReLU & 83.43 & 0.689 & 5.969\\
\bottomrule
\end{tabular}
\caption{\textbf{Activation, sparsity and accuracy at matched architecture and initialisation.}
ReLU increases the zero fraction slightly for bicycle while error worsens;
for boat, error improves despite fewer zeros and lower contribution Hoyer.}
\label{supp:tab:activation}

\end{table*}

\supplead{Preserving actual 3D accuracy.}
For all 213 chair observations, raw-$|h_j|$-ordered truncations retain the bias
and recompute Procrustes alignment. The chosen $k$ \emph{and every larger} $k$
must keep mean PA-MPJPE within 5\% of the full mean, accounting for
cancellation-induced nonmonotonicity.
Table~\ref{supp:tab:pa} reports how many channels meet this threshold.

\begin{table*}[tp]
\centering

\small\setlength{\tabcolsep}{9pt}
\begin{tabular}{@{}lrrrr@{}}
\toprule
Chair model & Width & Full error & Retained $k$ & Truncated error\\
\midrule
Deep linear $16\times64$ & 64 & 29.969 & 49 & 31.445\\
Endpoint GELU $8\times256$ & 256 & 9.694 & 52 & 10.132\\
Endpoint ReLU $6\times512$ & 512 & 4.313 & 152 & 4.518\\
\bottomrule
\end{tabular}
\caption{\textbf{Channels required to preserve chair PA-MPJPE within 5\%.}
FP32 mean-error thresholds use all chair examples and measure accuracy
against ground truth, complementing the output reconstruction thresholds in
Table~\ref{supp:tab:population}. Architectures and training runs vary across rows.}
\label{supp:tab:pa}

\end{table*}

\supplead{Concentration and accuracy.}
The concentration measurements describe how trained networks use their
output channels. Across eleven PASCAL3D+ categories, the association
between endpoint-minus-linear Hoyer and same-checkpoint accuracy gain is
uncertain (Spearman
$\rho=-0.445$, two-sided permutation $p=0.173$; descriptive category-bootstrap
95\% interval $[-0.866,0.375]$). For dining table, the Hoyer difference is
approximately 0.625, while endpoint error is 7.443 versus linear's 6.684.
These results support contribution concentration as a measure of output
compressibility, with accuracy evaluated separately. A matched depth and
width study of coefficient sparsity would help explain how this structure
develops; the accuracy grids in Section~\ref{supp:sweep} address architecture
selection.
\fi
\fi %

\clearpage
\endgroup

\end{document}